\documentclass[letterpaper]{article} 
\PassOptionsToPackage{table}{xcolor} 
\usepackage{aaai2027}    

\usepackage[hyphens]{url}  
\usepackage{graphicx}      
\usepackage{natbib}        
\usepackage{caption}       
\usepackage[table]{xcolor} 
\usepackage{multirow}
\usepackage{subcaption}
\usepackage{amsmath,amssymb}
\usepackage{utfsym}
\usepackage{indentfirst}

\definecolor{bg-green}{RGB}{220,243,220}
\definecolor{bg-blue}{RGB}{235,245,255}

\colorlet{bg-red}{bg-green}

\newcommand{\first}[1]{\cellcolor{bg-green}\textbf{#1}}

\newcommand{\second}[1]{\cellcolor{bg-blue}#1}

\usepackage{algorithm}
\usepackage{algorithmic}

\usepackage{newfloat}
\usepackage{listings}
\DeclareCaptionStyle{ruled}{labelfont=normalfont,labelsep=colon,strut=off} 
\floatstyle{ruled}
\newfloat{listing}{tb}{lst}{}
\floatname{listing}{Listing}

\usepackage{booktabs}

\title{CrackConcord: Evidence-Negotiated Semi-Supervised Vision-RWKV for Lightweight Multimodal Crack Segmentation}
\author{
    Hanxu Zhang\textsuperscript{\rm 1,2},
    Chen Jia\textsuperscript{\rm 1,2},
    Hui Liu\textsuperscript{\rm 1,2},
    Xu Cheng\textsuperscript{\rm 1,2}\corresponding,
    Fan Shi\textsuperscript{\rm 1,2}
}
\affiliations{
    \textsuperscript{\rm 1}Engineering Research Center of Learning-Based Intelligent System, Ministry of Education\\
    \textsuperscript{\rm 2}Key Laboratory of Computer Vision and System, Ministry of Education\\
    Tianjin University of Technology, Tianjin 300384, China\\
    \{zhanghanxu, liuhui1109\}@stud.tjut.edu.cn,
    \{jiachen, shifan\}@email.tjut.edu.cn, xu.cheng@ieee.org
}

\begin{document}

\maketitle

\begin{abstract}

Achieving robust pixel-level crack segmentation with limited annotated multimodal data and low computational cost remains challenging in structural inspection. Existing semi-supervised methods propagate pseudo labels from a single fused prediction, making them vulnerable to cross-modal noise, unreliable auxiliary responses, and confirmation bias in sparse crack regions. To address these limitations, we propose CrackConcord, a lightweight semi-supervised Vision-RWKV framework for multimodal crack segmentation. It comprises a two-stage encoder built upon the Conservation-Guided Topology Navigator (CGTN) backbone, a Reliability-Guided Cross-Modal Purification (RGCP) decoder, and an Evidence-Negotiated Pseudo-Label Consensus (ENPC) strategy. The CGTN backbone embeds Flow-Consistent Topology Regularization (FCTR) into Vision-RWKV, where flow-aware directional diffusion and recovery encourage long-range crack continuity while preserving thin structural details. RGCP uses RGB features as the anchor and employs Reliability-Gated Wavelet Dynamic Convolution (RGWDConv) to verify, refine, and selectively inject auxiliary responses, suppressing unreliable cross-modal evidence before prediction. For unlabeled data, ENPC reconciles fused, RGB, and representative auxiliary predictions, allowing reliable modality-specific evidence to correct uncertain fused pseudo labels and reduce confirmation bias. Experiments on three multimodal crack datasets demonstrate state-of-the-art (SOTA) label-efficient segmentation. On the light-field depth benchmark using only 25\% labeled data, CrackConcord achieves an F1 score of 0.8225 and an mIoU of 0.8481 with only 0.80M parameters.
The code is available at \url{https://github.com/zhxhzy/CrackConcord}.

\end{abstract}


\begin{figure}
    \centering
    \includegraphics[width=1\linewidth]{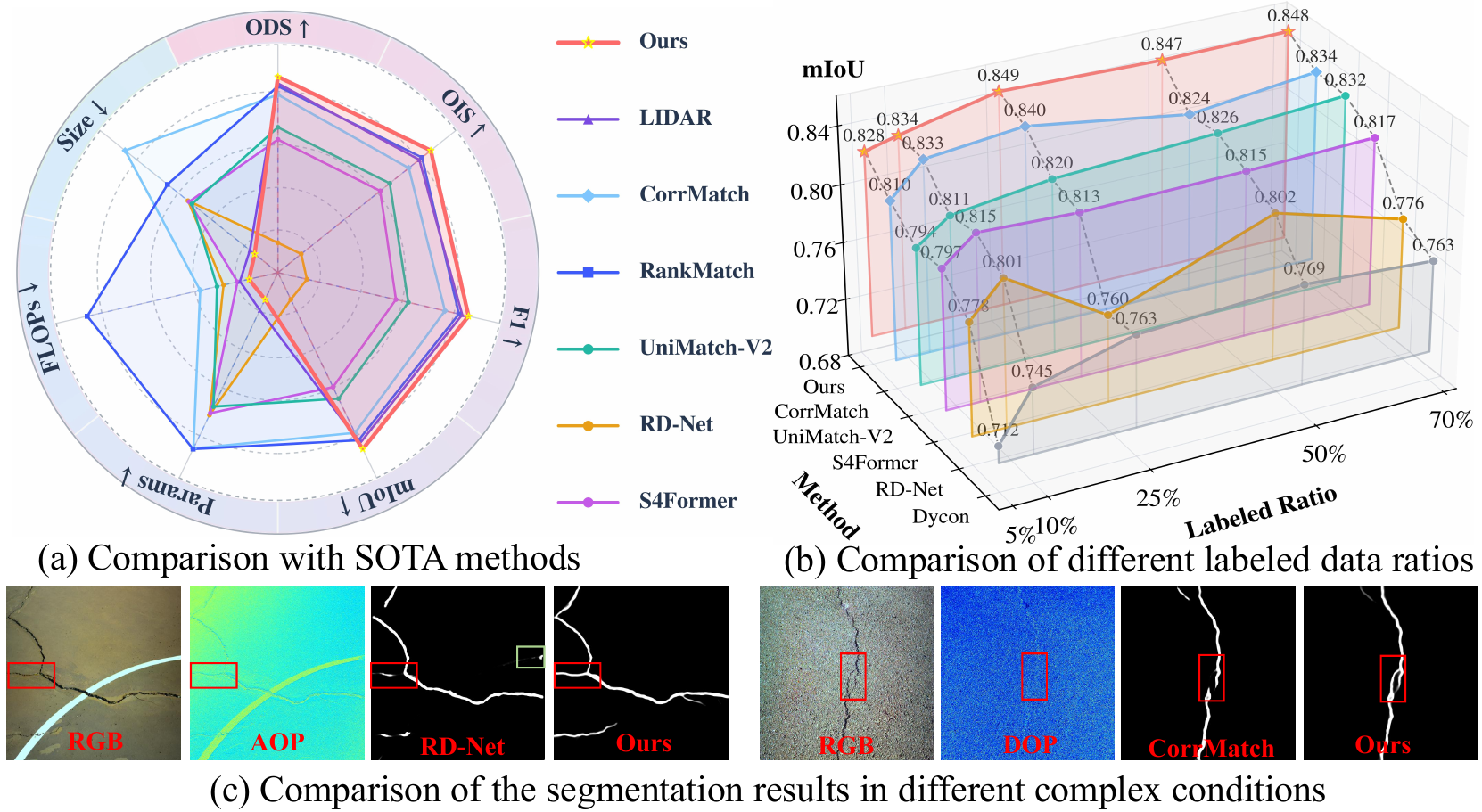}
        \vspace{-0.6cm}
    \caption{The performance of CrackConcord. (a) compares the computational requirements. (b) compares performance across varying labeled data ratios in CrackDepth. (c) visual comparison with other SOTA methods.}
    \label{fig:placeholder}
    \vspace{-0.6cm}
\end{figure}

\section{Introduction}

Pixel-level crack segmentation is essential for automated infrastructure inspection because it enables measuring crack width, length, branching, and connectivity. Early methods used handcrafted descriptors and structured prediction, such as CrackForest~\cite{shi2016crackforest}, or convolutional features, including DeepCrack~\cite{zou2019deepcrack} and the hierarchical network in~\cite{liu2019deepcrack}, to identify crack-like patterns. Encoder-decoder models, including FCN~\cite{long2015fully}, U-Net~\cite{ronneberger2015unet}, and DeepLabv3+~\cite{chen2018encoder}, improved multi-scale representation learning, while feature-pyramid designs~\cite{yang2020feature} and Transformer-based models such as SegFormer~\cite{xie2021segformer} and CrackFormer~\cite{liu2021crackformer} strengthened contextual modeling. Nevertheless, cracks are thin, sparse, irregular, and low-contrast, often confused with shadows, stains, joints, repair traces, textures, and sensor artifacts. Even a few missing pixels can disconnect correct predictions, making segmentation sensitive to boundary errors and structural discontinuities.

Most crack segmentation methods are fully supervised and RGB-based. Although RGB provides rich appearance cues, it can be unreliable for weak cracks or cluttered backgrounds. Multimodal sensing offers complementary information: depth reveals surface discontinuities, infrared captures thermal or material variations, and polarization emphasizes reflection-related structures. RGB-D methods, including FuseNet~\cite{hazirbas2016fusenet} and RDFNet~\cite{lee2017rdfnet}, demonstrate the value of depth cues for dense prediction. Multispectral and RGB-thermal methods, such as MFNet~\cite{ha2017mfnet}, RTFNet~\cite{sun2019rtfnet} and CAINet~\cite{lv2024context}, show the complementarity of appearance and thermal observations. Recent RGB-X frameworks, including CMX~\cite{zhang2023cmx}, CMNeXT~\cite{zhang2023cmnext}, and Sigma~\cite{wan2025sigma}, support diverse auxiliary modalities. Multimodal sensing improves crack perception beyond RGB-only observation. However, unreliable or misaligned auxiliary measurements can introduce noisy fusion responses, while accurate multimodal annotations for discontinuous cracks remain costly.

Semi-supervised learning reduces annotation cost using unlabeled inspection data. Mean Teacher~\cite{tarvainen2017mean} introduced an EMA teacher for consistency targets. FixMatch~\cite{sohn2020fixmatch} generates confidence-filtered pseudo labels from weak views to supervise strong views. Cross Pseudo Supervision (CPS)~\cite{chen2021semi} exchanges pseudo labels between two networks, while ST++~\cite{yang2022st} improves self-training through strong augmentation and stability-based retraining. UniMatch~\cite{yang2023unimatch} combines image- and feature-level perturbations for consistency. S4Former~\cite{hu2024training} extends semi-supervised segmentation to Vision Transformers. U2PL~\cite{wang2022u2pl} treats unreliable pseudo labels as negative supervision. CorrMatch~\cite{sun2024corrmatch} propagates high-confidence labels through pixel- and region-level correlation matching, while RankMatch~\cite{mai2024rankmatch} applies ranking-aware correlation consistency. UniMatch-V2~\cite{yang2025unimatchv2} strengthens consistency via pretrained encoders, unified perturbations, and complementary dropout. RD-Net~\cite{li2025boost} explores depth-guided co-training for semi-supervised segmentation. However, these methods remain insufficient for multimodal crack segmentation. Existing methods often overlook modality-dependent reliability and thin-crack topology. Noisy auxiliary responses may corrupt fused pseudo labels, while pixel-wise consistency alone cannot preserve weak and discontinuous crack structures.


To address these challenges, we propose CrackConcord, a lightweight semi-supervised Vision-RWKV framework for multimodal crack segmentation. Its two-stage CGTN encoder integrates Flow-Consistent Topology Regularization (FCTR) to preserve long-range crack continuity through direction-aware diffusion, perturbation, and recovery. For fusion, the Reliability-Guided Cross-Modal Purification (RGCP) decoder uses Reliability-Gated Wavelet Dynamic Convolution (RGWDConv) to refine cross-modal features and suppress unreliable auxiliary responses. Evidence-Negotiated Pseudo-Label Consensus (ENPC) negotiates fused, RGB, and representative auxiliary predictions, enabling reliable modality-specific evidence to correct uncertain pseudo labels and reduce confirmation bias. Experiments on three multimodal crack datasets demonstrate SOTA label-efficient performance with only 0.80M parameters.

Our main contributions are summarized as follows:
\begin{itemize}
\item We propose CrackConcord, a lightweight semi-supervised Vision-RWKV framework for multimodal crack segmentation that jointly addresses annotation scarcity, unreliable auxiliary sensing, and fragile thin-crack topology.

\item We embed FCTR into the CGTN backbone to preserve crack continuity, use RGWDConv in the RGCP decoder to suppress unreliable auxiliary responses during purification, and introduce ENPC to calibrate pseudo labels from fused, RGB, and representative auxiliary evidence.

\item Extensive experiments demonstrate that CrackConcord achieves SOTA performance under limited-label settings while maintaining a favorable accuracy-efficiency trade-off with only 0.80M parameters.
\end{itemize}

\section{Related Work}

\subsection{Multimodal Crack Perception}
\vspace{-0.1cm}
RGB-X segmentation leverages complementary sensing to reduce dense-prediction ambiguity. FuseNet~\cite{hazirbas2016fusenet} incorporates depth through RGB-D fusion, while RDFNet~\cite{lee2017rdfnet} performs multi-level residual fusion. MFNet~\cite{ha2017mfnet} explores real-time multispectral segmentation, and RTFNet~\cite{sun2019rtfnet} fuses RGB and thermal observations. CMX~\cite{zhang2023cmx} applies bidirectional cross-modal rectification and cross-attentional fusion, whereas CMNeXT~\cite{zhang2023cmnext} supports arbitrary modality combinations using a Self-Query Hub and Parallel Pooling Mixer. SMMCL~\cite{dong2024understanding} enhances discriminability through cross- and intra-modal contrast. SSRS~\cite{ma2024multilevel} combines CNN and Transformer representations for local detail and global semantics, while PrimKD~\cite{hao2024primkd} uses an RGB-only teacher to guide RGB-D fusion. However, these methods mainly target generic fully supervised segmentation. In crack inspection, degraded or misaligned auxiliary modalities may introduce noisy responses, requiring fusion that preserves complementary evidence while suppressing modality-specific noise.

\begin{figure*}[!t]
    \centering
    \includegraphics[
        width=0.96\textwidth
    ]{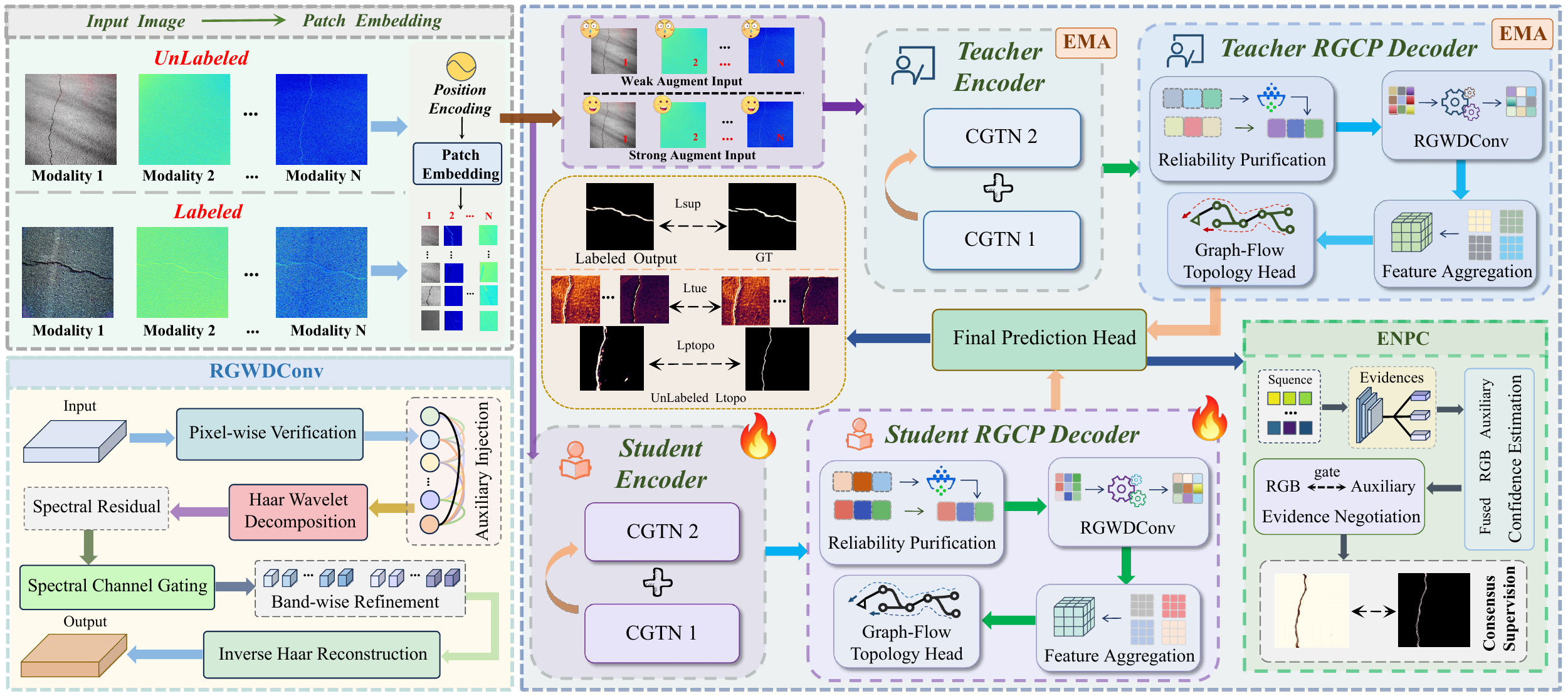}
    \vspace{-0.2cm}
\caption{Overall framework of CrackConcord. Parallel Teacher-Student branches use a two-stage CGTN encoder and RGCP decoder. RGCP purifies and aggregates cross-modal features, while ENPC provides confidence-aware unlabeled supervision.}
    \label{fig:overall}
    \vspace{-0.3cm}
\end{figure*}

\subsection{Receptance Weighted Key Value Model}
\vspace{-0.1cm}
RWKV~\citep{peng2023rwkv} combines Transformer-like parallel training with RNN-like inference efficiency, achieving linear complexity through recurrent state transfer with exponential decay. Vision-RWKV~\citep{duan2025vision} adapted it to vision using bidirectional WKV and Q-Shift spatial mixing, achieving competitive ViT-level performance at lower cost. RWKV has since been extended to diverse vision tasks: Restore-RWKV~\citep{yang2025restore} combines recurrent WKV attention with omnidirectional token shifting for medical restoration; URWKV~\citep{xu2025urwkv} decomposes degraded features into complementary state representations for low-light recovery; BSBP-RWKV~\citep{zhou2024bsbp} integrates Perona-Malik diffusion and boundary preservation for medical segmentation; and Zig-RiR~\citep{chen2025zig} employs a nested RWKV-in-RWKV structure for dense prediction. Despite this progress, existing RWKV designs remain suboptimal for fine-grained crack segmentation: fixed Q-Shift operations cannot adapt to curvilinear geometry, while content-agnostic aggregation may amplify background noise and weaken boundary continuity.
\section{Method}


\subsection{Overall Architecture}
\vspace{-0.1cm}
\label{sec:overall}

As illustrated in Figure~\ref{fig:overall}, CrackConcord receives a multimodal input set $\mathcal{X}=\{X^{0},X^{1},\ldots,X^{M-1}\}$, where $X^{0}$ denotes RGB and the remaining inputs are auxiliary modalities. Each modality is processed by a structurally identical two-stage CGTN encoder. Following patch embedding, stacked CGTN blocks equipped with FCTR produce modality-specific representations $\{F_{1}^{m},F_{2}^{m}\}_{m=0}^{M-1}$. These features are passed to the RGCP decoder, where RGB serves as the reference and auxiliary features are verified and selectively refined through RGWDConv. The purified stage-wise features are aggregated and projected to generate the fused crack prediction. During semi-supervised training, the EMA teacher produces fused and modality-specific predictions for unlabeled samples. ENPC negotiates fused, RGB, and representative auxiliary evidence to supervise the student.

\begin{figure*}[!t]
    \centering
    \includegraphics[
        width=1\textwidth
    ]{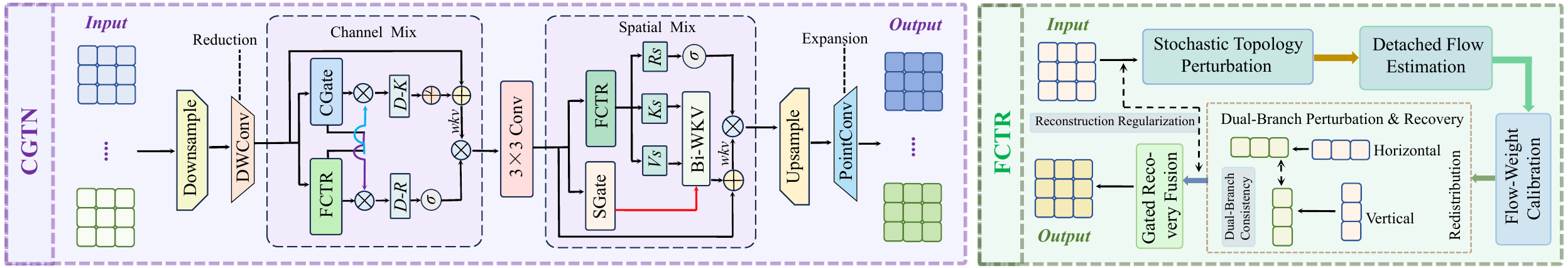}
    \vspace{-0.2cm}
     \vspace{-0.3cm}
\caption{Structures of CGTN and FCTR. CGTN enhances topology-aware representation via FCTR-integrated Channel and Spatial Mix, while FCTR preserves continuity through stochastic topology perturbation and flow-guided reconstruction.}
    \label{CGTN}
    \vspace{-0.2cm}
\end{figure*}

\subsection{Conservation-Guided Topology Navigator}
\vspace{-0.1cm}
\label{sec:cgtn}

Vision-RWKV efficiently aggregates long-range tokens, but sparse and fragmented cracks require direction-sensitive topology modeling. As illustrated in Figure~\ref{CGTN},  CGTN equips each RWKV block with Flow-Consistent Topology Regularization (FCTR), with adaptive gating controlling its injection into Spatial Mix and Channel Mix.

Given $\mathbf{X}\in\mathbb{R}^{B\times N\times C}$, we reshape it into $\mathbf{X}_{2d}\in\mathbb{R}^{B\times C\times H\times W}$. During training, FCTR is stochastically activated; otherwise, it returns the original tokens. When activated, a lightweight estimator predicts a two-dimensional flow field from a detached feature copy:
\begin{equation}
\mathbf{q}=\tanh\!\left(\Phi_f(\operatorname{sg}(\mathbf{X}_{2d}))\right),
\end{equation}
where $\operatorname{sg}(\cdot)$ denotes stop-gradient. Normalized and smoothed horizontal and vertical flow magnitudes define
$\alpha_h^{\nu}$ and $\alpha_v^{\nu}$ for each branch, which guide
directional feature redistribution:
\begin{equation}
\mathbf{D}^{\nu}
=
\alpha_h^{\nu}\odot\mathcal{B}_{h}(\mathbf{X}_{2d})
+
\alpha_v^{\nu}\odot\mathcal{B}_{v}(\mathbf{X}_{2d}),
\qquad
\nu\in\{d,o\},
\end{equation}
where $\mathcal{B}_{h}$ and $\mathcal{B}_{v}$ are horizontal and vertical average filters. The original and redistributed features are interpolated as:
\begin{equation}
\widetilde{\mathbf{X}}^{\nu}
=
(1-\rho)\mathbf{X}_{2d}
+
\rho\mathbf{D}^{\nu},
\qquad
\nu\in\{d,o\},
\end{equation}
where $\rho$ is the perturbation ratio. $\mathbf{D}^{d}$ uses directional weights derived from the estimated flow $\mathbf q$, whereas $\mathbf{D}^{o}$ uses weights derived from its orthogonal counterpart $\mathbf{q}^{\perp}=(-q_v,q_h)$.

A lightweight condensation network recovers topology-aware responses:
\begin{equation}
\mathbf{Y}^{\nu}
=
\mathcal{C}\!\left(\widetilde{\mathbf{X}}^{\nu}\right)
+
\mathbf{X}_{2d},
\qquad
\nu\in\{d,o\},
\end{equation}
where $\mathcal{C}(\cdot)$ denotes the condensation network. $\mathbf{Y}^{d}$ and $\mathbf{Y}^{o}$ are the flow-aligned and orthogonal-flow recoveries, respectively, and are fused by
\begin{equation}
\mathbf{X}_{f}
=
\mathbf{g}_{f}\odot\mathbf{Y}^{d}
+
(1-\mathbf{g}_{f})\odot\mathbf{Y}^{o},
\end{equation}
This perturbation-and-recovery process encourages reconstruction of fragmented thin cracks. FCTR is regularized by a reconstruction loss $\mathcal{L}_{\mathrm{rec}}$ between recovered and original features and a dual-branch consistency loss $\mathcal{L}_{\mathrm{dc}}$ between the directional and orthogonal recovery branches:
\begin{equation}
\mathcal{L}_{\mathrm{FCTR}}
=
\lambda_{\mathrm{rec}}\mathcal{L}_{\mathrm{rec}}
+
\lambda_{\mathrm{dc}}\mathcal{L}_{\mathrm{dc}}.
\end{equation}

The adaptive gate serves only as an interface. Its spatial and channel outputs regulate Spatial Mix decay and Channel Mix interpolation, respectively.

In Spatial Mix, FCTR produces $\mathbf{X}_{f}^{s}$, which is interpolated with the original tokens before key, value, and receptance projection:
\begin{equation}
\mathbf{X}_{\eta}^{s}
=
\boldsymbol{\mu}_{\eta}\odot\mathbf{X}
+
(1-\boldsymbol{\mu}_{\eta})\odot\mathbf{X}_{f}^{s},
\end{equation}
where $\eta\in\{k,v,r\}$ indexes the mixing ratios. The spatial gate adjusts RWKV decay before bidirectional WKV aggregation and receptance gating.

Channel Mix independently obtains $\mathbf{X}_{f}^{c}$ through FCTR. The channel gate calibrates key and receptance interpolation before feature fusion. The resulting channel transformation is receptance-gated.

\subsection{Reliability-Guided Cross-Modal Purification}
\vspace{-0.1cm}
\label{sec:rgcp}

RGCP receives two-stage modality features
$\{\mathbf{F}_{\ell}^{0},\mathbf{F}_{\ell}^{1},\ldots,
\mathbf{F}_{\ell}^{M-1}\}_{\ell=1}^{2}$, where $\mathbf{F}_{\ell}^{0}$ denotes RGB and the remainder are auxiliary features. RGB acts as the stage-wise anchor,
$\mathbf{A}_{\ell}=\mathbf{F}_{\ell}^{0}$, while each auxiliary stream is verified before spectral fusion.

For $\mathbf{F}_{\ell}^{m}$, Cross-Modal Evidence Verification estimates edge, uncertainty, and reliability responses from RGB and auxiliary features. The resulting gate $\mathbf{g}_{\mathrm{ver}}^{m}$ retains only locally reliable auxiliary evidence:
\begin{equation}
\mathbf{S}_{\ell}^{m}
=
\mathbf{A}_{\ell}
+
\Psi(\mathbf{F}_{\ell}^{m})
\odot
\mathbf{g}_{\mathrm{ver}}^{m}
\odot
\mathbf{r}_{\ell}^{m},
\end{equation}
where $\Psi(\cdot)$ is a lightweight depthwise refinement and
$\mathbf{r}_{\ell}^{m}$ is reliability modulated by uncertainty. A low-rank bilinear bridge then forms a compact interaction seed:
\begin{equation}
\mathbf{Q}_{\ell}^{m}
=
\Pi_{\mathrm{out}}\!\left(
\operatorname{ReLU}
\left(
\Pi_{0}(\mathbf{A}_{\ell})
\odot
\Pi_{m}(\mathbf{S}_{\ell}^{m})
\right)
\right),
\end{equation}
where $\Pi_{0}$ and $\Pi_{m}$ are low-rank $1\times1$ projections, while $\Pi_{\mathrm{out}}$ restores the decoder dimension. A learned gate balances the anchor and interaction responses to produce $\mathbf{B}_{\ell}^{m}$.

Given anchor $\mathbf{X}$ and auxiliary feature $\mathbf{Y}$, RGWDConv projects both into a compact space. Their modality roles may be exchanged during reverse refinement. A pixel verifier $\mathbf{g}_{p}$ combines reliability, uncertainty, and feature discrepancy, while $\mathbf{g}_{c}$ is a pooled channel gate. The verified auxiliary response is injected as:
$\widetilde{\mathbf{X}}
=
\mathbf{X}
+
\gamma\,\Psi_{a}(\mathbf{Y})
\odot
\mathbf{g}_{p}
\odot
\mathbf{g}_{c}$,
where $\gamma$ is a learnable residual scale. Auxiliary evidence passes both spatial and channel verification before updating the current anchor input.

A 2-D Haar transform decomposes $\widetilde{\mathbf{X}}$ and $\mathbf{Y}$ into one low-frequency and three high-frequency bands. Their features, anchor high-frequency energy, and verification responses predict spectral channel gates, normalized band weights, and FiLM-style kernel modulation:
\begin{equation}
\mathbf{O}_{q}
=
\,
\operatorname{DW}_{q}^{\phi_{q}}
\left(
\left[
\widetilde{\mathbf{X}}_{q}
+
\overline{\mathbf{g}_{p}}
\odot
\left(
\mathbf{Y}_{q}-\widetilde{\mathbf{X}}_{q}
\right)
\right]
\odot
\overline{\mathbf{g}_{c}}
\right),
\end{equation}
where $\overline{\mathbf{g}_{p}}$ and $\overline{\mathbf{g}_{c}}$ are downsampled gates, and $\phi_q$ modulates the $q$-th depthwise kernel. Inverse Haar reconstruction, residual refinement, projection, and the anchor shortcut then produce the RGWDConv output.

For each auxiliary modality, serial RGB--auxiliary--RGB refinement and parallel pairwise refinement yield $\mathbf{P}_{1}^{m}$ and $\mathbf{P}_{2}^{m}$. Their interaction is further refined and combined with the bilinear seed:
\begin{equation}
\mathbf{T}_{\ell}^{m}
=
\mathcal{R}_{3}
\left(
\mathcal{W}_{3}
(\mathbf{P}_{1}^{m}\odot\mathbf{P}_{2}^{m},\mathbf{A}_{\ell})
\right)
+
\mathbf{B}_{\ell}^{m},
\end{equation}
where $\mathcal{W}_{i}$ and $\mathcal{R}_{i}$ denote the $i$-th RGWDConv and residual rectification block, respectively. This dual-path cascade preserves RGB-compatible auxiliary evidence after repeated reliability-guided refinement. Purified auxiliary responses are accumulated with a residual RGB shortcut as $\mathbf{Z}_{\ell}=2\mathbf{A}_{\ell}+\sum_{m=1}^{M-1}\mathbf{T}_{\ell}^{m}$.
The second-stage feature is mixed with the preceding stage, and the aligned stage features are summed as $\mathbf{F}_{\mathrm{agg}}$.


A graph-flow head predicts edge, skeleton, endpoint, junction, and normalized two-dimensional flow responses from $\mathbf{F}_{\mathrm{agg}}$. The first four outputs form a residual topology gate that modulates the aggregated feature. Projection, dynamic upsampling, grouped convolution, dropout, and two $1\times1$ layers then generate the final crack prediction.

\begin{table*}[!t]
\centering
\vspace{-0.2cm}
\setlength{\tabcolsep}{3pt}
\renewcommand{\arraystretch}{1.1}
\resizebox{\textwidth}{!}{
\Large
\begin{tabular}{c|l|c|cccc|cccc|ccc}
\hline
\multirow{2}{*}{Type} 
& \multirow{2}{*}{Methods} 
& \multirow{2}{*}{Year} 
& \multicolumn{4}{c|}{IRTCrack (RGB+Infrared)} 
& \multicolumn{4}{c|}{CrackDepth (RGB+Depth)} 
& \multirow{2}{*}{FLOPs} 
& \multirow{2}{*}{Params} 
& \multirow{2}{*}{Size} \\
\cline{4-11}
& & & ODS & OIS & F1 & mIoU 
& ODS & OIS & F1 & mIoU & & & \\
\hline

\multirow{7}{*}{\rotatebox[origin=c]{90}{Fully-supervised}}
& CMNeXT 
& CVPR 2023 
& 0.8256 & 0.8299 & 0.8406 & 0.8508 
& 0.8031 & 0.8063 & 0.8026 & 0.8352 
& 44.76G & 57.63M & 660MB \\

& CMX 
& TITS 2023 
& 0.8184 & 0.8244 & 0.8468 & 0.8463 
& 0.8017 & 0.8032 & 0.8032 & 0.8336 
& 56.99G & 66.56M & 762MB \\

& CAINet 
& TMM 2024 
& 0.8216 & 0.8294 & 0.8367 & 0.8453 
& 0.8054 & 0.8080 & 0.8044 & 0.8358 
& 37.28G & 10.31M & 138MB \\

& PrimKD 
& MM 2024 
& 0.8271 & 0.8345 & 0.8457 & 0.8518 
& 0.8010 & 0.8082 & 0.8013 & 0.8338 
& 114.42G & 139.85M & 1597MB \\

& SSRS 
& TGRS 2024 
& 0.8198 & 0.8274 & 0.8420 & 0.8441 
& 0.8143 & 0.8158 & 0.8133 & 0.8425 
& 679.09G & 615.64M & 7322MB \\

& Sigma 
& WACV 2025 
& 0.8260 & 0.8322 & 0.8545 & 0.8513 
& 0.8168 & 0.8176 & 0.8147 & 0.8437 
& 63.43G & 41.68M & 553MB \\

& LIDAR 
& MM 2025 
& 0.8305 & 0.8316 & \second{0.8625} & \second{0.8548} 
& \second{0.8213} & 0.8237 & \second{0.8204} & \second{0.8465} 
& 33.33G & 5.35M & 78MB \\

\hline

\multirow{7}{*}{\rotatebox[origin=c]{90}{Semi-supervised}}
& CorrMatch 
& CVPR 2024 
& 0.8253 & 0.8416 & 0.8518 & 0.8493 
& 0.8117 & 0.8135 & 0.8079 & 0.8402 
& 102.14G & 63.85M & 1127MB \\

& RankMatch 
& CVPR 2024 
& \second{0.8312} & \second{0.8466} & 0.8591 & 0.8540 
& 0.8189 & \second{0.8264} & 0.8180 & 0.8447 
& 297.54G & 64.10M & 770MB \\

& S4Former 
& CVPR 2024 
& 0.8071 & 0.8253 & 0.8339 & 0.8361 
& 0.7733 & 0.7856 & 0.7723 & 0.8126 
& 37.68G & 48.92M & 588MB \\

& Dycon 
& CVPR 2025 
& 0.7574 & 0.7792 & 0.7913 & 0.8040 
& 0.6803 & 0.7012 & 0.7061 & 0.7634 
& \second{18.72G} & \second{3.14M} & \second{41MB} \\

& RD-Net 
& CVPR 2025 
& 0.7330 & 0.7560 & 0.7741 & 0.7850 
& 0.6850 & 0.7085 & 0.7077 & 0.7597 
& 61.71G & 49.73M & 598MB \\

& UniMatch-V2 
& TPAMI 2025 
& 0.8177 & 0.8321 & 0.8407 & 0.8439 
& 0.7837 & 0.7949 & 0.7813 & 0.8196 
& 72.92G & 46.14M & 565MB \\

& \textbf{Ours} 
& AAAI 2027
& \first{0.8450} & \first{0.8603} 
& \first{0.8724} & \first{0.8643} 
& \first{0.8240} & \first{0.8318} 
& \first{0.8225} & \first{0.8481} 
& \first{17.77G} & \first{0.80M} & \first{38MB} \\

\hline
\end{tabular}
}
\vspace{-0.2cm}
\caption{Performance and complexity comparison with dual-modal 
inputs across the IRTCrack and CrackDepth datasets. 
Fully-supervised and semi-supervised methods use 100\% and 25\% 
of the training labels, respectively. 
Best results are in \colorbox{bg-green}{\textbf{green}}, 
and second-best results are in \colorbox{bg-blue}{blue}.}
\label{tab:dual_modal_results_1}
\end{table*}

\begin{table*}[!t]

  \vspace{-0.2cm}
\setlength{\tabcolsep}{2.5pt}
\renewcommand{\arraystretch}{1.1}

\centering
\begingroup
\fontsize{9.545}{11}\selectfont
\begin{tabular*}{0.985\textwidth}{@{\extracolsep{\fill}}l|cccccc|cccccc}
\hline
\multirow{2}{*}{Methods}  & \multicolumn{6}{c|}{CrackPolar (RGB+[$0^\circ,45^\circ,90^\circ,135^\circ$])} & \multicolumn{6}{c}{CrackPolar (RGB+[$0^\circ,45^\circ,90^\circ,135^\circ$]+AOP)} \\
\cline{2-13}
 & \makebox[0.9cm][c]{ODS} & \makebox[0.9cm][c]{OIS} & \makebox[0.9cm][c]{F1} & \makebox[0.9cm][c]{mIoU} & \makebox[1.1cm][c]{FLOPs} & \makebox[1.2cm][c]{Params} & \makebox[0.9cm][c]{ODS} & \makebox[0.9cm][c]{OIS} & \makebox[0.9cm][c]{F1} & \makebox[0.9cm][c]{mIoU} & \makebox[1.1cm][c]{FLOPs} & \makebox[1.2cm][c]{Params} \\
\hline
CorrMatch$^{\mathrm{SSL}}$ & 0.7173 & 0.7395 & 0.7064 & 0.7763 & 200.21G & 134.38M & \second{0.7660} & \second{0.7814} & \second{0.7501} & \second{0.8077} & 232.91G & 157.89M \\
RD-Net$^{\mathrm{SSL}}$ & \second{0.7540} & \second{0.7781} & \second{0.7429} & 0.7992 & 154.27G & 124.33M & 0.7333 & 0.7576 & 0.7223 & 0.7858 & 185.12G & 149.19M \\
Dycon$^{\mathrm{SSL}}$ & 0.6426 & 0.6748 & 0.6475 & 0.7390 & \first{31.93G} & \second{6.68M} & 0.6290 & 0.6661 & 0.6424 & 0.7314 & \first{36.34G} & \second{7.86M} \\
S4Former$^{\mathrm{SSL}}$ & 0.7349 & 0.7552 & 0.7230 & 0.7866 & 86.95G & 121.51M & 0.7337 & 0.7527 & 0.7234 & 0.7862 & 103.37G & 145.70M \\
LIDAR$^{\mathrm{FS}}$ & 0.7503 & 0.7543 & 0.7383 & \second{0.8015} & 83.34G & 13.35M & 0.7576 & 0.7647 & 0.7467 & 0.8023 & 100.01G & 16.01M \\
\textbf{Ours}$^{\mathrm{SSL}}$ & \first{0.7720} & \first{0.7960} & \first{0.7607} & \first{0.8119} & \second{46.62G} & \first{1.94M} & \first{0.7738} & \first{0.7825} & \first{0.7606} & \first{0.8132} & \second{ 56.23G} & \first{2.33M} \\
\hline
\multirow{2}{*}{Methods} & \multicolumn{6}{c|}{CrackPolar (RGB+[$0^\circ,45^\circ,90^\circ,135^\circ$]+DOP)} & \multicolumn{6}{c}{CrackPolar (RGB+[$0^\circ,45^\circ,90^\circ,135^\circ$]+AOP+DOP)} \\
\cline{2-13}
 & \makebox[0.9cm][c]{ODS} & \makebox[0.9cm][c]{OIS} & \makebox[0.9cm][c]{F1} & \makebox[0.9cm][c]{mIoU} & \makebox[1.1cm][c]{FLOPs} & \makebox[1.2cm][c]{Params} & \makebox[0.9cm][c]{ODS} & \makebox[0.9cm][c]{OIS} & \makebox[0.9cm][c]{F1} & \makebox[0.9cm][c]{mIoU} & \makebox[1.1cm][c]{FLOPs} & \makebox[1.2cm][c]{Params} \\
\hline
CorrMatch$^{\mathrm{SSL}}$ & \second{0.7672} & \second{0.7818} & \second{0.7521} & \second{0.8084} & 232.91G & 157.89M & \second{0.7682} & \second{0.7810} & \second{0.7551} & \second{0.8083} & 265.60G & 181.39M \\
RD-Net$^{\mathrm{SSL}}$ & 0.7525 & 0.7724 & 0.7431 & 0.7988 & 185.12G & 149.19M & 0.7399 & 0.7616 & 0.7291 & 0.7900 & 215.97G & 174.06M \\
Dycon$^{\mathrm{SSL}}$ & 0.6735 & 0.7041 & 0.6768 & 0.7545 & \first{36.34G} & \second{7.86M} & 0.6217 & 0.6564 & 0.6278 & 0.7291 & \first{40.75G} & \second{9.04M} \\
S4Former$^{\mathrm{SSL}}$ & 0.7172 & 0.7383 & 0.7093 & 0.7764 & 103.37G & 145.70M & 0.7368 & 0.7575 & 0.7275 & 0.7882 & 119.80G & 169.90M \\
LIDAR$^{\mathrm{FS}}$ & 0.7608 & 0.7633 & 0.7476 & 0.8044 & 100.01G & 16.01M & 0.7588 & 0.7668 & 0.7479 & 0.8031 & 116.68G & 18.68M \\
\textbf{Ours}$^{\mathrm{SSL}}$ & \first{0.7730} & \first{0.7828} & \first{0.7609} & \first{0.8129} & \second{ 56.23G} & \first{2.33M} & \first{0.7739} & \first{0.7839} & \first{0.7609} & \first{0.8132} & \second{65.84G} & \first{2.71M} \\
\hline
\end{tabular*}
\endgroup

\vspace{-0.2cm}
\caption{Performance and complexity comparison with multimodal inputs on the CrackPolar dataset. Best results are in \colorbox{bg-green}{\textbf{green}}, and second-best results are \colorbox{bg-blue}{blue}.}
\label{tab:multimodal_results}
\vspace{-0.4cm}
\end{table*}

\begin{table*}[t!]
\centering

  \vspace{-0.2cm}

\setlength{\tabcolsep}{3pt} 
\renewcommand{\arraystretch}{1.1} 

\begin{tabular}{l|cccc|cccc|cccc}
\hline
\multirow{2}{*}{Methods} & \multicolumn{4}{c|}{5\% Labeled Ratio} & \multicolumn{4}{c|}{10\% Labeled Ratio} & \multicolumn{4}{c}{25\% Labeled Ratio} \\
\cline{2-13}
 & ODS & OIS & F1 & mIoU & ODS & OIS & F1 & mIoU & ODS & OIS & F1 & mIoU \\
\hline
Dycon$^{\mathrm{SSL}}$ & 0.5873 & 0.6369 & 0.5955 & 0.7117 & 0.6447 & 0.6716 & 0.6752 & 0.7453 & 0.6803 & 0.7012 & 0.7061 & 0.7634 \\
RD-Net$^{\mathrm{SSL}}$ & 0.7182 & 0.7391 & 0.7248 & 0.7776 & 0.7574 & 0.7714 & 0.7561 & 0.8013 & 0.6850 & 0.7085 & 0.7077 & 0.7597 \\
S4Former$^{\mathrm{SSL}}$ & 0.7466 & 0.7681 & 0.7483 & 0.7967 & 0.7771 & 0.7922 & 0.7752 & 0.8151 & 0.7733 & 0.7856 & 0.7723 & 0.8126 \\
UniMatch-V2$^{\mathrm{SSL}}$ & 0.7445 & 0.7670 & 0.7449 & 0.7943 & 0.7700 & 0.7880 & 0.7685 & 0.8107 & 0.7837 & 0.7949 & 0.7813 & 0.8196 \\
CorrMatch$^{\mathrm{SSL}}$ & 0.7652 & 0.7775 & 0.7454 & 0.8103 & \second{0.8030} & \second{0.8113} & 0.7990 & \second{0.8330} & 0.8117 & 0.8135 & 0.8079 & 0.8402 \\
RankMatch$^{\mathrm{SSL}}$ & \second{0.7953} & \second{0.8046} & \first{0.7940} & \second{0.8274} & 0.8027 & 0.8100 & \second{0.7999} & 0.8328 & \second{0.8189} & \second{0.8264} & \second{0.8180} & \second{0.8447} \\
\textbf{Ours}$^{\mathrm{SSL}}$ & \first{0.7961} & \first{0.8106} & \first{0.7940} & \first{0.8282} & \first{0.8043} & \first{0.8167} & \first{0.8042} & \first{0.8341} & \first{0.8240} & \first{0.8318} & \first{0.8225} & \first{0.8481}  \\
\hline
\multirow{2}{*}{Methods} & \multicolumn{4}{c|}{50\% Labeled Ratio} & \multicolumn{4}{c|}{70\% Labeled Ratio} & \multicolumn{4}{c}{90\% Labeled Ratio} \\
\cline{2-13}
 & ODS & OIS & F1 & mIoU & ODS & OIS & F1 & mIoU & ODS & OIS & F1 & mIoU \\
\hline
Dycon$^{\mathrm{SSL}}$ & 0.6836 & 0.7098 & 0.7185 & 0.7692 & 0.6768 & 0.7037 & 0.7051 & 0.7635 & 0.6688 & 0.7125 & 0.6988 & 0.7599 \\
RD-Net$^{\mathrm{SSL}}$ & 0.7589 & 0.7732 & 0.7582 & 0.8016 & 0.7189 & 0.7354 & 0.7202 & 0.7765 & 0.5451 & 0.6053 & 0.5393 & 0.6806 \\
S4Former$^{\mathrm{SSL}}$ & 0.7766 & 0.7889 & 0.7757 & 0.8146 & 0.7807 & 0.7900 & 0.7784 & 0.8174 & 0.8011 & 0.8094 & 0.7983 & 0.8309 \\
UniMatch-V2$^{\mathrm{SSL}}$ & 0.7926 & 0.8022 & 0.7929 & 0.8255 & 0.8015 & 0.8088 & 0.8007 & 0.8316 & 0.8102 & 0.8176 & 0.8076 & 0.8381 \\
CorrMatch$^{\mathrm{SSL}}$ & 0.7907 & 0.8019 & 0.7862 & 0.8237 & 0.8044 & 0.8126 & 0.8027 & 0.8338 & 0.8157 & 0.8224 & 0.8132 & 0.8418 \\
RankMatch$^{\mathrm{SSL}}$ & \second{0.8129} & \second{0.8191} & \second{0.8107} & \second{0.8402} & \second{0.8149} & \second{0.8233} & \second{0.8111} & \second{0.8428} & \second{0.8216} & \second{0.8286} & \second{0.8185} & \second{0.8469} \\
\textbf{Ours}$^{\mathrm{SSL}}$ & \first{0.8219} & \first{0.8295} & \first{0.8195} & \first{0.8468} & \first{0.8242} & \first{0.8311} & \first{0.8228} & \first{0.8481} & \first{0.8252} & \first{0.8323} & \first{0.8239} & \first{0.8491} \\
\hline
\end{tabular}
  \vspace{-0.2cm}
\caption{Performance comparison of semi-supervised methods under different labeled ratios on the CrackDepth dataset. Best results are in \colorbox{bg-green}{\textbf{green}}, and second-best results are \colorbox{bg-blue}{blue}.}
\label{tab:semi_supervised_ratios}
\vspace{-0.4cm}
\end{table*}

\begin{figure*}
    \centering
    \includegraphics[width=0.98\linewidth]{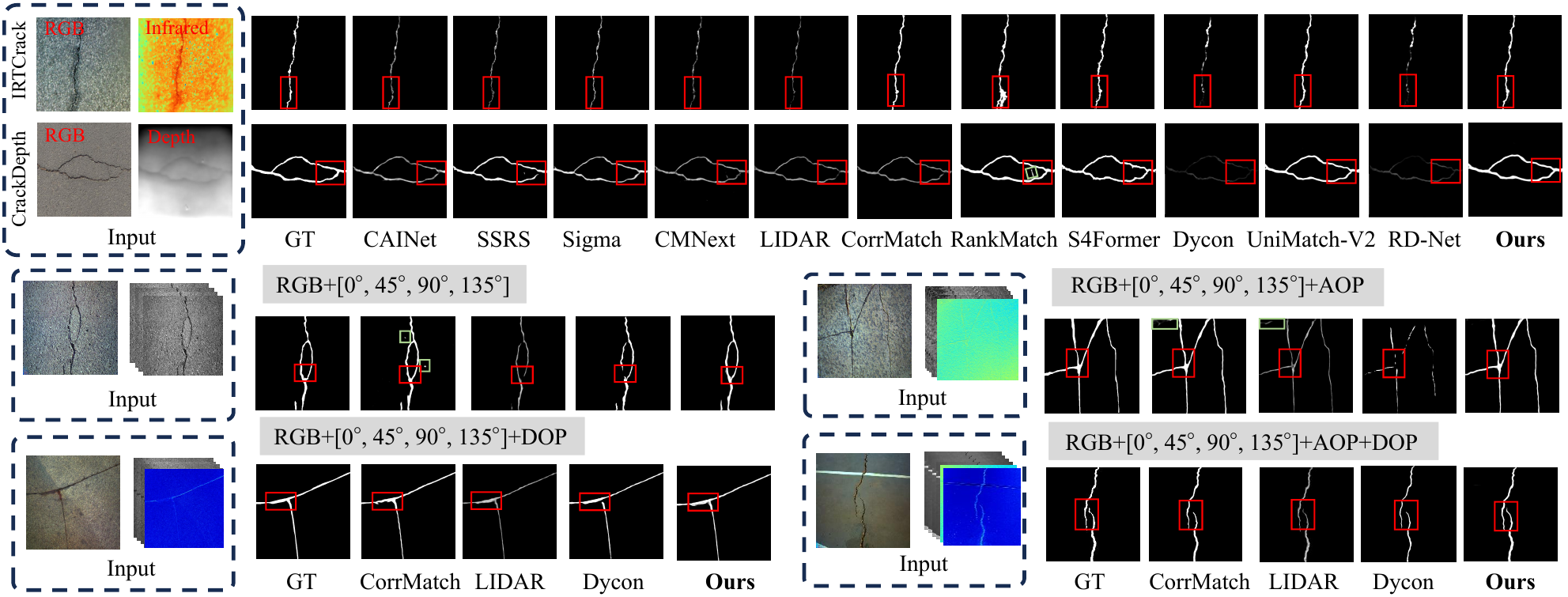}
      \vspace{-0.3cm}
    \caption{Visualization comparison for dual-modal and multimodal inputs. Red boxes mark critical regions and green boxes mark noisy regions.}
    \label{vision}
    \vspace{-0.6cm}
\end{figure*}

\subsection{Evidence-Negotiated Pseudo-Label Consensus}
\vspace{-0.1cm}
\label{sec:enpc}

Conventional weak-to-strong consistency directly transfers fused teacher predictions, which becomes unreliable when sensing streams provide conflicting crack evidence. CrackConcord introduces ENPC to refine unlabeled supervision using fused and modality-specific teacher predictions.

For unlabeled $\mathcal{X}_{u}$, the EMA teacher $f_{\bar{\theta}}$ processes $\mathcal{A}_{w}(\mathcal{X}_{u})$, whereas the student $f_{\theta}$ receives $\mathcal{A}_{s}(\mathcal{X}_{u})$. ENPC uses their fused, RGB, and representative auxiliary predictions, while optional topology outputs support structural regularization. For multimodal inputs, $a$ denotes the representative auxiliary head, while all auxiliary modalities still contribute to the fused prediction. Let $\mathbf{p}^{k}=\sigma(\mathbf{z}^{k})$ for $k\in\{f,r,a\}$, where teacher probabilities are detached.

ENPC measures branch confidence by its distance from the decision boundary:
\begin{equation}
\mathbf{c}^{k}
=
2\left|
\mathbf{p}^{k}_{t}-\frac{1}{2}
\right|,
\qquad
k\in\{f,r,a\},
\end{equation}
Fused confidence weights reliable distillation, whereas modality confidence determines whether a branch can correct uncertain fused predictions. For $\mathcal{B}=\{(a,r),(r,a)\}$, let $\mathbf{y}^{i}_{t}=\mathbb{I}(\mathbf{p}^{i}_{t}>0.5)$ and define
\begin{equation}
\mathbf{G}_{i\rightarrow j}
=
\left(1-\mathbf{c}^{f}\right)
\odot\mathbf{c}^{i}
\odot\mathbf{y}^{i}_{t}.
\end{equation}
Thus, only confident positive modality evidence intervenes when the fused branch is uncertain.

The fused output receives confidence-weighted soft distillation:
\begin{equation}
\mathcal{L}_{f}
=
\frac{1}{|\Omega|}
\sum_{\xi\in\Omega}
\mathbf{c}^{f}(\xi)
\left(
\mathbf{p}^{f}_{s}(\xi)
-
\mathbf{p}^{f}_{t}(\xi)
\right)^{2},
\end{equation}
where $\Omega$ denotes the pixel domain. For each ordered pair, the confident source supervises both the target-specific and fused student outputs:
\begin{equation}
\begin{aligned}
\mathcal{L}_{\mathrm{cross}}
=&\ 
\frac{1}{2|\Omega|}
\sum_{(i,j)\in\mathcal{B}}
\sum_{\xi\in\Omega}
\mathbf{G}_{i\rightarrow j}(\xi)
\mathcal{D}_{i\rightarrow j}(\xi), \\
\mathcal{D}_{i\rightarrow j}
=&\ 
\operatorname{BCE}(\mathbf{p}^{j}_{s},\mathbf{y}^{i}_{t})
+
\operatorname{BCE}(\mathbf{p}^{f}_{s},\mathbf{y}^{i}_{t}).
\end{aligned}
\end{equation}

When the fused and modality-specific predictions are all unreliable, ENPC minimizes fused-student entropy under
$\mathbf{M}_{\mathrm{chaos}}
=
(1-\mathbf{c}^{f})
\odot
[1-\max(\mathbf{c}^{r},\mathbf{c}^{a})]$.
Using binary entropy $\mathcal{H}(\cdot)$, $\mathcal{L}_{\mathrm{ent}}$ is averaged within this mask. The complete ENPC objective is
\begin{equation}
\mathcal{L}_{\mathrm{ENPC}}
=
\lambda_{\mathrm{enpc}}
\left(
\mathcal{L}_{f}
+
\mathcal{L}_{\mathrm{cross}}
+
0.1\mathcal{L}_{\mathrm{ent}}
\right),
\end{equation}

To complement pixel-wise evidence negotiation, lightweight topology-aware regularization is applied to unlabeled predictions. A confidence-guided pseudo-topology term applies soft-clDice to the consensus of fused, RGB, and auxiliary teacher predictions, while uncertainty-weighted structural distillation transfers edge, skeleton, endpoint, junction, and flow cues near uncertain teacher skeletons. We denote these terms by $\mathcal{L}_{\mathrm{ptopo}}$ and $\mathcal{L}_{\mathrm{tue}}$, respectively:
\begin{equation}
\mathcal{L}_{\mathrm{topo}}
=
\mathcal{L}_{\mathrm{ptopo}}
+
\mathcal{L}_{\mathrm{tue}},
\end{equation}

All unlabeled objectives share the ramp-up weight
\begin{equation}
w(e)
=
\begin{cases}
\lambda_{\mathrm{cons}}
\exp[-5(1-e/E_r)^2],
& e<E_r,\\
\lambda_{\mathrm{cons}},
& e\geq E_r,
\end{cases}
\end{equation}
which suppresses unstable unlabeled supervision early in training.

For labeled samples, $\mathcal{L}_{\mathrm{sup}}$ combines BCE--Dice, warm-started soft-clDice, and auxiliary structural supervision. The complete objective is
\begin{equation}
\mathcal{L}
=
\mathcal{L}_{\mathrm{sup}}
+
w(e)
\left(
\mathcal{L}_{\mathrm{ENPC}}
+
\mathcal{L}_{\mathrm{topo}}
\right)
+
\mathcal{L}_{\mathrm{FCTR}}.
\end{equation}

After each step, the teacher is EMA-updated with
$\beta_t=\min(1-\frac{1}{t+1},\beta)$, and its buffers follow the student.

\section{Experiments}
\subsection{Datasets}
\vspace{-0.1cm}
\indent \textbf{IRTCrack}~\citep{liu2022asphalt_1}:
Contains 448 paired RGB and infrared images. Thermal cues improve crack visibility under challenging conditions.

\textbf{CrackDepth}~\citep{liu2025lidar}:
Contains 655 paired RGB and depth images captured by a light field camera. Depth provides complementary cues for crack discrimination.

\textbf{CrackPolar}~\citep{liu2025lidar}:
Contains 986 multimodal samples with RGB, AoP, DoP, and polarization images at four angles. Polarization information enhances crack contrast under varying materials and illumination.

\vspace{-0.2cm}

\subsection{Implementation Details}
\vspace{-0.1cm}
\label{gen_inst}

\indent\textbf{Experimental Settings.} The proposed framework was implemented using PyTorch 2.1.2 and trained with a batch size of 1 on an NVIDIA RTX 4090 GPU under Ubuntu 22.04 LTS. Across all experiments, fully supervised (FS) and semi-supervised (SSL) methods use 100\% and 25\% labeled data, respectively. All semi-supervised methods used the same augmentation protocol. We trained the network for 65 epochs using AdamW with a weight decay of 0.01 and an initial learning rate of $1 \times 10^{-3}$, decayed to $1 \times 10^{-6}$ using PolyLR. All input images were resized to $512 \times 512$.

\textbf{Evaluation Metrics.} We used four metrics to evaluate CrackConcord’s
performance: F1 Score, Optimal Dataset Scale (ODS), Optimal Image
Scale (OIS), and mean Intersection over Union (mIoU).

\subsection{Comparison with SOTA methods}
\vspace{-0.05cm}
\vspace{-0.1cm}
\textbf{Comparative Experiments on Dual Modality.} As shown in Table~\ref{tab:dual_modal_results_1} and Figure~\ref{vision}, CrackConcord achieves SOTA performance on the IRTCrack and CrackDepth datasets compared to 13 methods. It yields the highest F1 and mIoU on both datasets while maintaining the fewest parameters at 0.80M, the lowest FLOPs of 17.77G, and the smallest model size of 38MB. Compared with Dycon~\cite{assefa2025dycon}, the second-most efficient method in FLOPs, CrackConcord improves F1 and mIoU by 11.64 and 8.47 percentage points, respectively, on the CrackDepth dataset. CrackConcord delivers superior accuracy with exceptional parameter efficiency, making it suitable for edge deployment.

\textbf{Comparative Experiments on Multiple Modalities.} Table~\ref{tab:multimodal_results} and Figure~\ref{vision} evaluate CrackConcord across four polarization modality combinations on the CrackPolar dataset. CrackConcord consistently dominates all four configurations, achieving the highest ODS, OIS, F1, and mIoU metrics. In the most complex seven-modal setting, it yields the top F1 of 0.7609 and mIoU of 0.8132. Compared to CorrMatch, CrackConcord achieves superior accuracy with substantially fewer parameters and a lower computational cost, demonstrating highly efficient scaling to multimodal inputs.

\textbf{Comparative Experiments on Different Labeled Ratios.} Table~\ref{tab:semi_supervised_ratios} compares CrackConcord with leading methods across 5\% to 90\% ratios on CrackDepth. It achieves the best F1 and mIoU across nearly all settings, demonstrating robustness in both label-scarce and label-abundant regimes. At 5\% labels, it attains 0.7940 F1 and 0.8282 mIoU, matching RankMatch in F1 and outperforming it by 0.08\% in mIoU. The advantage persists at moderate ratios, surpassing RankMatch by 0.43\% F1 at 10\% labels and maintaining the lead at 25\% with 0.8225 F1 and 0.8481 mIoU. As supervision increases to 50\%--90\%, CrackConcord remains consistently first, achieving 0.8239 F1 and 0.8491 mIoU at 90\%.

\begin{table}[!t]
\centering

\setlength{\tabcolsep}{4pt}
\renewcommand{\arraystretch}{1.05}
\begin{tabular}{c|cccc}
\hline
Scan Type & ODS & OIS & F1 & mIoU \\ \hline
GBST
& 0.8206 & \second{0.8297} & \second{0.8201} & 0.8459 \\

OmniShift
& \second{0.8211} & 0.8288 & 0.8198 & \second{0.8463} \\

Q-Shift
& 0.8194 & 0.8287 & 0.8184 & 0.8449 \\

ParaSnake
& 0.8187 & 0.8279 & 0.8163 & 0.8445 \\

DiagSnake
& 0.8164 & 0.8258 & 0.8155 & 0.8426 \\

SASS
& 0.8193 & 0.8292 & 0.8186 & 0.8449 \\

w/o Recon.
& 0.8188 & 0.8282 & 0.8169 & 0.8445 \\

w/o Dual-Cons.
& 0.8209 & 0.8291 & 0.8190 & 0.8458 \\

\textbf{Ours}
& \first{0.8240} & \first{0.8318} & \first{0.8225} & \first{0.8481} \\ \hline
\end{tabular}
  \vspace{-0.3cm}
\caption{Ablation of scanning strategies. Best results are in \colorbox{bg-green}{\textbf{green}}, and second-best results are \colorbox{bg-blue}{blue}.}
\label{tab:ablation_study1}
  \vspace{-0.2cm}
\end{table}

\begin{table}[t]
\centering

\setlength{\tabcolsep}{2pt}
\renewcommand{\arraystretch}{1.03}
\resizebox{\columnwidth}{!}{%
\begin{tabular}{ccc|cccc}
\hline
ENPC & FCTR & RGWDConv & ODS & OIS & F1 & mIoU \\ \hline

\usym{2713} & \usym{2717} & \usym{2717}
& 0.8197 & 0.8282 & 0.8187 & 0.8451 \\

\usym{2717} & \usym{2713} & \usym{2717}
& 0.8059 & 0.8174 & 0.8061 & 0.8363 \\

\usym{2717} & \usym{2717} & \usym{2713}
& 0.8060 & 0.8196 & 0.8064 & 0.8360 \\

\usym{2713} & \usym{2713} & \usym{2717}
& \second{0.8209} & 0.8277 & \second{0.8200} & \second{0.8460} \\

\usym{2713} & \usym{2717} & \usym{2713}
& 0.8204 & \second{0.8286} & 0.8199 & 0.8456 \\

\usym{2717} & \usym{2713} & \usym{2713}
& 0.8122 & 0.8235 & 0.8114 & 0.8402 \\

\usym{2713} & \usym{2713} & \usym{2713}
& \first{0.8240} & \first{0.8318} & \first{0.8225} & \first{0.8481}\\ \hline

\end{tabular}%
}
  \vspace{-0.3cm}
\caption{Ablation of components within CrackConcord. Best results are in \colorbox{bg-green}{\textbf{green}}, and second-best results are \colorbox{bg-blue}{blue}.}
\label{tab:ss_type}
  \vspace{-0.4cm}
\end{table}

\begin{table}[t]
\centering

\setlength{\tabcolsep}{4pt}
\renewcommand{\arraystretch}{1.08}

\begin{tabular}{c|cccc}
\hline
Strategy & ODS & OIS & F1 & mIoU \\ \hline
Mean Teacher
& 0.8181 & 0.8264 & 0.8156 & 0.8435 \\

CPS
& 0.7906 & 0.8148 & 0.7778 & 0.8219 \\

FixMatch
& \second{0.8212} & \second{0.8299} & \second{0.8182} & \second{0.8459} \\

MixMatch
& 0.8210 & 0.8286 & 0.8181 & 0.8456 \\

UDA
& 0.8201 & 0.8289 & 0.8165 & 0.8451 \\

\textbf{Ours}
& \first{0.8240} & \first{0.8318} & \first{0.8225} & \first{0.8481} \\ \hline
\end{tabular}%
  \vspace{-0.3cm}
\caption{Comparison of semi-supervised learning strategies. Best results are in \colorbox{bg-green}{\textbf{green}}, and second-best results are \colorbox{bg-blue}{blue}.}
\label{tab:aug_strategy}
  \vspace{-0.55cm}
\end{table}

\subsection{Ablation Studies}
\vspace{-0.1cm}

\textbf{Ablation on Core Components.} Table~\ref{tab:ss_type} evaluates ENPC, FCTR, and RGWDConv. The ENPC-only baseline achieves an F1 of 0.8187 and an mIoU of 0.8451. Adding FCTR improves F1 to 0.8200, while RGWDConv provides complementary reliability-aware fusion of auxiliary features. Combining FCTR and RGWDConv without ENPC causes a noticeable performance drop, indicating that reliable cross-modal fusion alone cannot fully resolve pseudo-label errors. The complete model achieves the best F1 of 0.8225 and mIoU of 0.8481, exceeding the strongest incomplete configuration by 0.25\% and 0.21\%, respectively.

\textbf{Ablation on Semi-supervised Strategies.} Table~\ref{tab:aug_strategy} compares ENPC with representative semi-supervised learning strategies, including Mean Teacher~\cite{tarvainen2017mean}, CPS~\cite{chen2021semi}, FixMatch~\cite{sohn2020fixmatch}, MixMatch~\cite{berthelot2019mixmatch}, and UDA~\cite{xie2020unsupervised}. Unlike generic consistency objectives, ENPC reconciles fused, RGB, and representative auxiliary predictions under pseudo-label uncertainty. It achieves the best results across all metrics, surpassing FixMatch by 0.43\% in F1 and 0.22\% in mIoU. This confirms the benefit of modality-specific evidence for reliable pseudo-label refinement.

\indent\textbf{Ablation on Scanning Strategies.} Table~\ref{tab:ablation_study1} compares FCTR with several scanning and shift strategies. Our method achieves the best results on all metrics, improving F1 over GBST~\cite{zhang2026scrwkv} by 0.24\% and mIoU over OmniShift~\cite{yang2025restore} by 0.18\%. Removing reconstruction regularization or dual-branch consistency reduces F1 by 0.56\% and 0.35\%, respectively. This verifies the effectiveness of both objectives for topology recovery.

﻿

\vspace{-0.2cm}

\section{Conclusion}
\label{sec:conclusion}
We presented CrackConcord, a lightweight semi-supervised Vision-RWKV framework for multimodal crack segmentation under limited annotations and unreliable auxiliary sensing. Its CGTN backbone incorporates FCTR to preserve thin-crack continuity through direction-aware feature propagation. The RGCP decoder uses RGB-guided RGWDConv to selectively integrate useful auxiliary evidence while suppressing noisy responses. For unlabeled samples, ENPC reconciles fused, RGB, and representative auxiliary predictions to refine uncertain pseudo labels and mitigate confirmation bias. Extensive experiments demonstrate that CrackConcord delivers strong label-efficient segmentation performance while maintaining a lightweight architecture suitable for practical structural inspection. Future work will improve robustness to sensor degradation, misalignment, and missing modalities, while exploring self-supervised pretraining and cross-domain adaptation to reduce annotation dependence. Extending the framework to corrosion, spalling, and other structural defects is another promising direction.

\section*{Acknowledgments}
This work was supported by the Beijing-Tianjin-Hebei Natural Science Foundation Cooperation Project under Grant 25JJJJC0009 and by the National Natural Science Foundation of China under Grants 62603498, 62603497, 62272342, and U23A20481.


\bibliography{aaai2027}


\end{document}